\documentclass[]{fairmeta}
\usepackage{horizonlab}

\usepackage{mathtools}
\usepackage[capitalize,noabbrev]{cleveref}

\newcommand{\logoleft}{}
\newcommand{\logoright}{}

\title{
Do We Need Agents at Test Time? \\
Rethinking Agentic Vision-and-Language Navigation
}

\author[1]{\calmfont{Liwei Zhu}}
\author[1,\ddagger]{\calmfont{Sen Wang}}
\author[1]{\calmfont{Leyan Zhou}}
\author[1]{\calmfont{Yunfei Bao}}
\author[1]{\calmfont{Miao Kang}}
\author[2]{\calmfont{Jie Wang}}
\author[1,\dagger]{\calmfont{Sanping Zhou}}

\affiliation[1]{\calmfont{Institute of Artificial Intelligence and Robotics, Xi'an Jiaotong University}}
\affiliation[2]{\calmfont{University of Science and Technology of China}}

\contribution[\ddagger]{Project leader}
\contribution[\dagger]{Corresponding author}

\metadata[Code]{
\url{https://github.com/Liwei-Zhu/A2G}
}

\metadata[Webpage]{
\url{https://Liwei-Zhu.github.io/A2G/}
\hfill
\smash{
    \raisebox{-0.15cm}{
        \includegraphics[height=1.05cm]{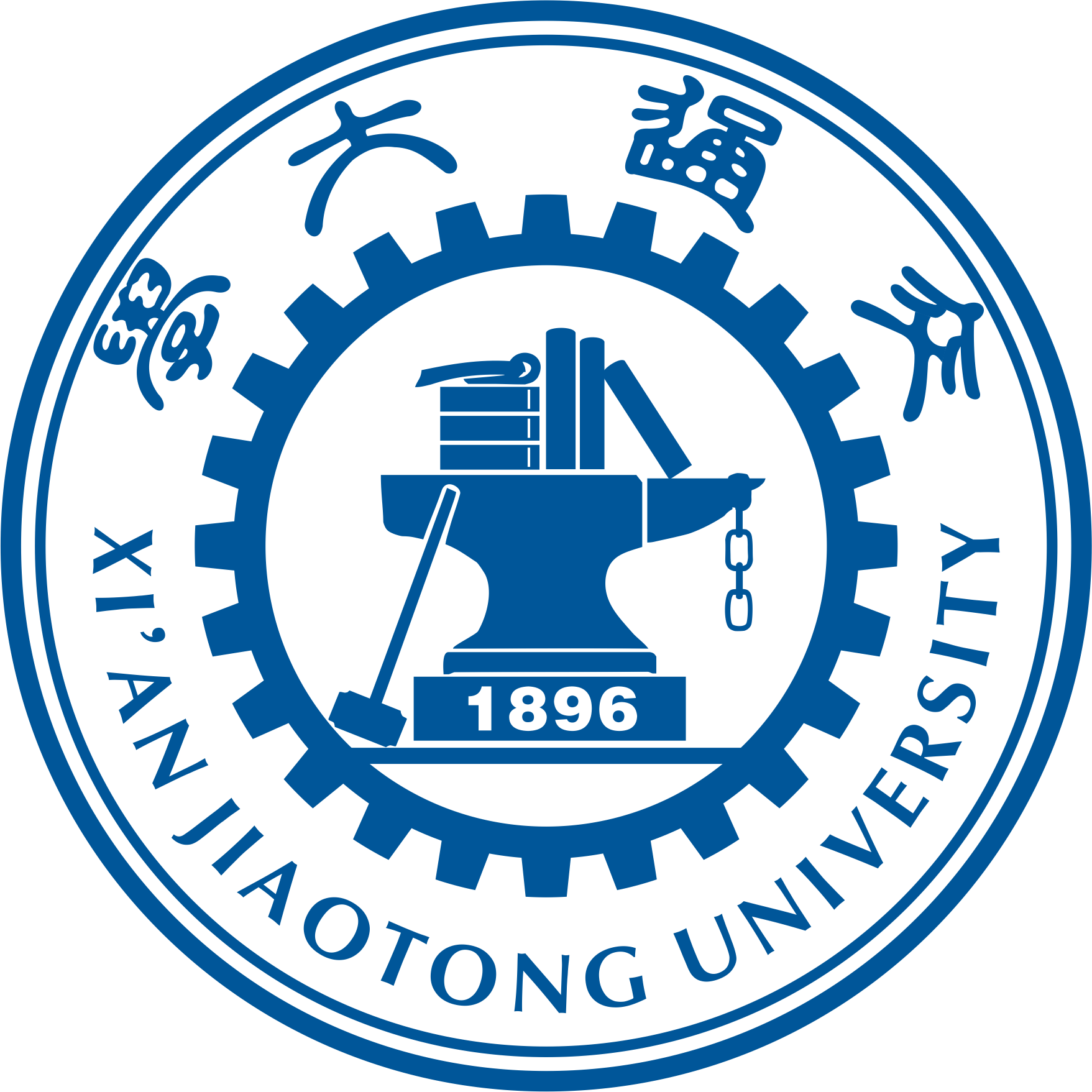}
        \hspace{0.12cm}
        \includegraphics[height=1.05cm]{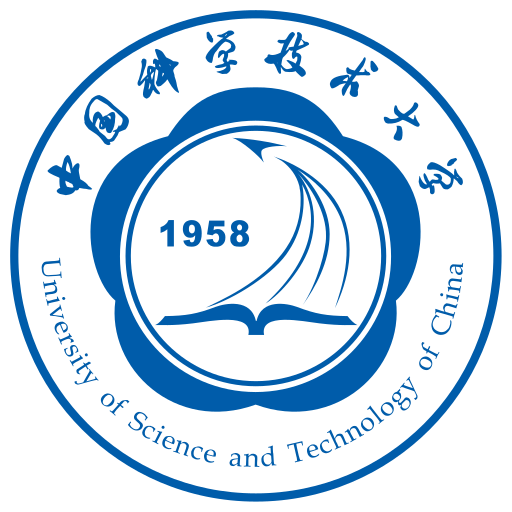}
    }
}
}

\begin{document}

% sec/sec00_abstract.tex must contain ONLY abstract text
% (no \begin{abstract}...\end{abstract} environment).
\abstract{
Does adaptive navigation require a planning agent at test time? Existing agentic vision-and-language navigation (VLN) methods rely on online reasoning to orchestrate skills, verify task progress, and recover from deviations. We observe that, while navigation tasks vary, much of their decision logic is shared across instructions and environments. This motivates \textbf{A2G} (\textbf{A}gents to \textbf{G}raphs), a framework that shifts agentic reasoning from online decision-making to offline policy construction. A2G compiles navigation experience into a reusable, executable policy graph through offline multi-agent collaboration. By tracing failures along graph dependencies and jointly revising skill interfaces, completion criteria, and recovery branches, agents iteratively refine the graph while keeping all underlying models frozen. At deployment, the graph remains fixed, yet its execution path adapts to real-time observations without online agent calls. Using only 5\% of the R2R-CE training split, A2G achieves a success rate of \textbf{82.1\%} on monocular R2R-CE Val-Unseen, surpassing all prior methods with \textbf{zero online planning-agent calls}. To better serve the embodied AI community, all code, compiled policy graphs, and the complete real-world deployment code for the Unitree G1 humanoid robot will be publicly released.

}

\maketitle

% =====================================================================
% Main paper
% =====================================================================

\section{Introduction}
\label{sec:intro}

Vision-and-language navigation (VLN) requires a robot to follow natural language instructions in unfamiliar environments using visual observations~\citep{anderson2018vln,krantz2020beyond}. Recent advances in large language models (LLMs) and vision-language models (VLMs) have given rise to \emph{agentic navigation}~\citep{zhou2024navgpt,li2026agenticnav,xin2026agentvlnagenticvisionandlanguagenavigation,chen2026harnessvln,zhou2026navgpt3harnessingcontexthierarchical}. In this paradigm, a planning agent interprets observations and execution history to decide which skill to invoke, when to advance to the next subgoal, and how to recover from deviations. Such reasoning allows robots to adapt their behavior to unexpected situations during navigation.

A common assumption underlying this paradigm is that high-level decisions require online agent reasoning. Each invocation of the agent, however, introduces additional computation and latency into the control loop. Recent efforts mitigate this overhead by reducing the frequency of agent calls~\citep{xiong2026sfconav,shi2026navharnessadaptivegoalsagentic} or overlapping reasoning with motion execution~\citep{wei2026ground,huang2026sedualvln}. Both strategies retain the planning agent at deployment. This raises a more fundamental question: \emph{Do we need a planning agent at test time for adaptive navigation?}

Our starting point is a simple observation: \textbf{while navigation tasks vary, much of their decision logic is shared.} Consider a robot instructed to find a bedroom or a kitchen. In either case, repeated forward actions with little displacement suggest a blockage, revisiting the same location may indicate a loop, and a predicted stop requires evidence of task completion. The observations underlying these decisions vary across episodes, yet the rules for interpreting them can recur across instructions and environments. This distinction suggests that such rules can be derived offline and then directly reused at deployment.

\begin{figure}[t]
    \centering
    \includegraphics[width=\linewidth]{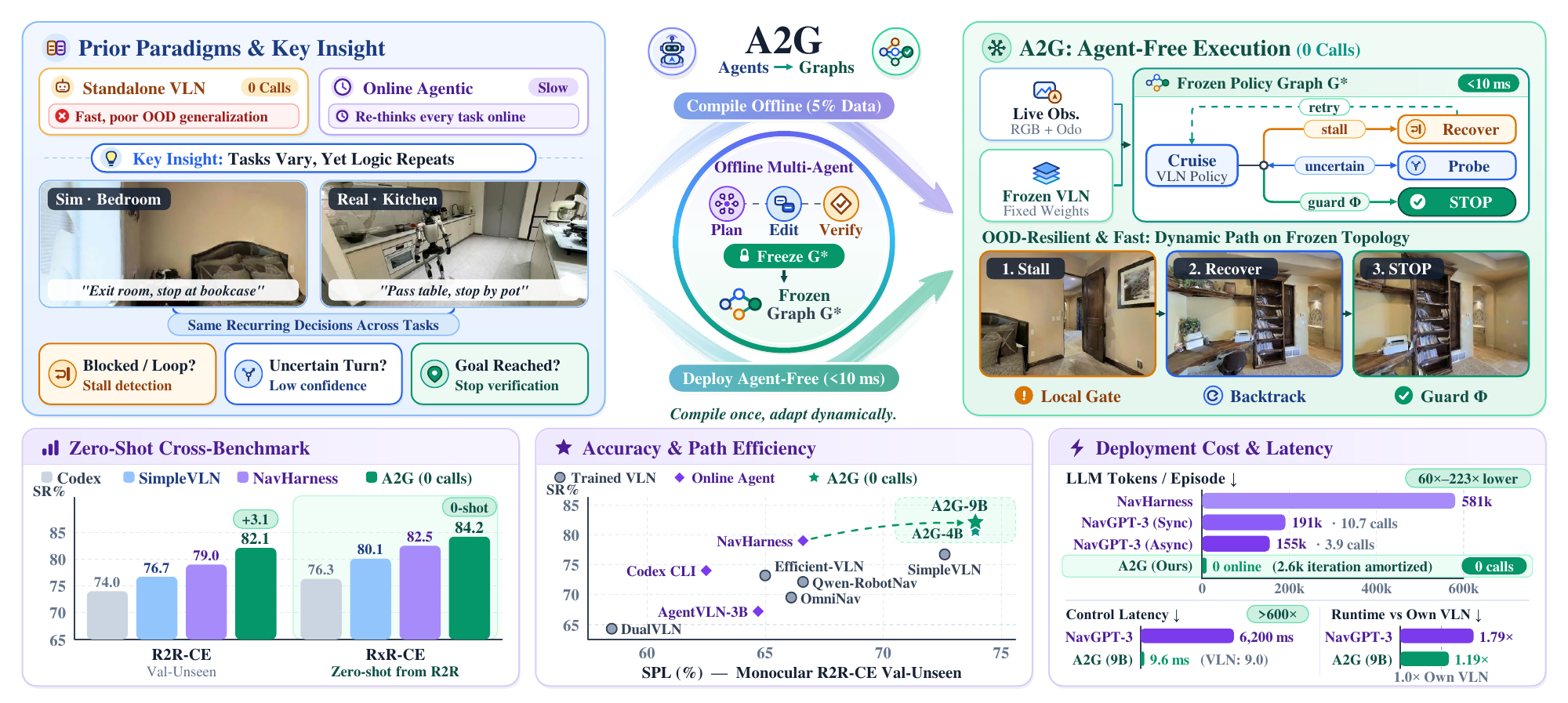}
    \caption{\textbf{Overview of A2G.}
    \emph{Top:} Using 5\% of R2R-CE training episodes, A2G compiles shared decision logic offline into a frozen policy graph $G^{\star}$ for zero-call adaptive execution (stall recovery, probing, and arrival gating).
    \emph{Bottom:} A2G reaches 82.1\% SR on R2R-CE and 84.2\% zero-shot on RxR-CE while cutting tokens by 60$\times$--223$\times$ (0 online, 2.6k amortized offline) and control latency by $>600\times$.}
    \label{Figure1}
\end{figure}

Motivated by this observation, we propose \textbf{A2G} (\textbf{A}gents to \textbf{G}raphs; Fig.~\ref{Figure1}), a framework that shifts agentic reasoning from \emph{online decision-making} to \emph{offline policy construction}. The key idea is to compile reasoning over past navigation experiences into a reusable, executable policy graph. The graph specifies which skills to invoke, what evidence to collect, and under what conditions to continue, advance, or recover. At deployment, the graph remains frozen, while its execution path adapts to incoming observations and skill outputs. This enables closed-loop navigation without online planning-agent calls.

Learning such a graph from execution experience presents two closely coupled challenges. First, \textbf{failure attribution is ambiguous}. A navigation failure may arise from a missing recovery branch, a misconfigured skill, or a premature subgoal exit. The final outcome alone reveals little about which part of the graph should be revised. Second, \textbf{decisions across the graph are interdependent}. For example, distinguishing a temporary blockage from successful arrival may require progress measurements that the preceding skill does not expose. Revising a completion criterion may therefore require corresponding changes to upstream skill outputs and downstream recovery branches.

To address these challenges, A2G evolves the policy graph through offline multi-agent collaboration. We introduce \emph{Failure-Aware Context Routing}, which exploits graph dependencies to distribute execution evidence among specialized agents. A coordinator identifies recurring failures across episodes, subgraph agents inspect local skill executions, and a checkpoint agent contrasts successful and failed trajectories at shared decision points. We further introduce \emph{Bidirectional Contract Negotiation}, through which agents revise the evidence each subgraph must provide, its exit conditions, and the corresponding recovery branches. The graph is iteratively refined through execution, diagnosis, and revision, with all underlying skill models kept frozen.

Using approximately 5\% of the R2R-CE training split for offline graph optimization, A2G achieves \textbf{82.1\% success rate} on monocular R2R-CE Val-Unseen, with \textbf{zero online planning-agent calls}. These results suggest that agents can contribute to adaptive navigation through the policies they construct offline, even in their absence at deployment. Our main contributions are summarized as follows:

\begin{enumerate}[leftmargin=*, label=\arabic*., topsep=2pt, itemsep=2pt, parsep=0pt]
\item We introduce \textbf{A2G}, shifting agentic reasoning from online decision-making to offline policy construction by compiling shared navigation decision logic into a frozen, reusable policy graph whose execution path adapts to real-time observations without online agent calls.

\item We combine Failure-Aware Context Routing with Bidirectional Contract Negotiation among coordinator, subgraph, and checkpoint agents to jointly refine evidence interfaces, exit gates, and recovery branches with all skill weights frozen.

\item Using only 5\% of the R2R-CE training split, A2G reaches 82.1\% SR on monocular R2R-CE Val-Unseen with zero online agent calls, transfers zero-shot to RxR-CE Val-Unseen (84.2\% SR), and demonstrates closed-loop deployment on a Unitree G1 humanoid robot.
\end{enumerate}

\section{Method}
\label{sec:method}

\begin{figure}[t]
    \centering
    \includegraphics[width=\linewidth]{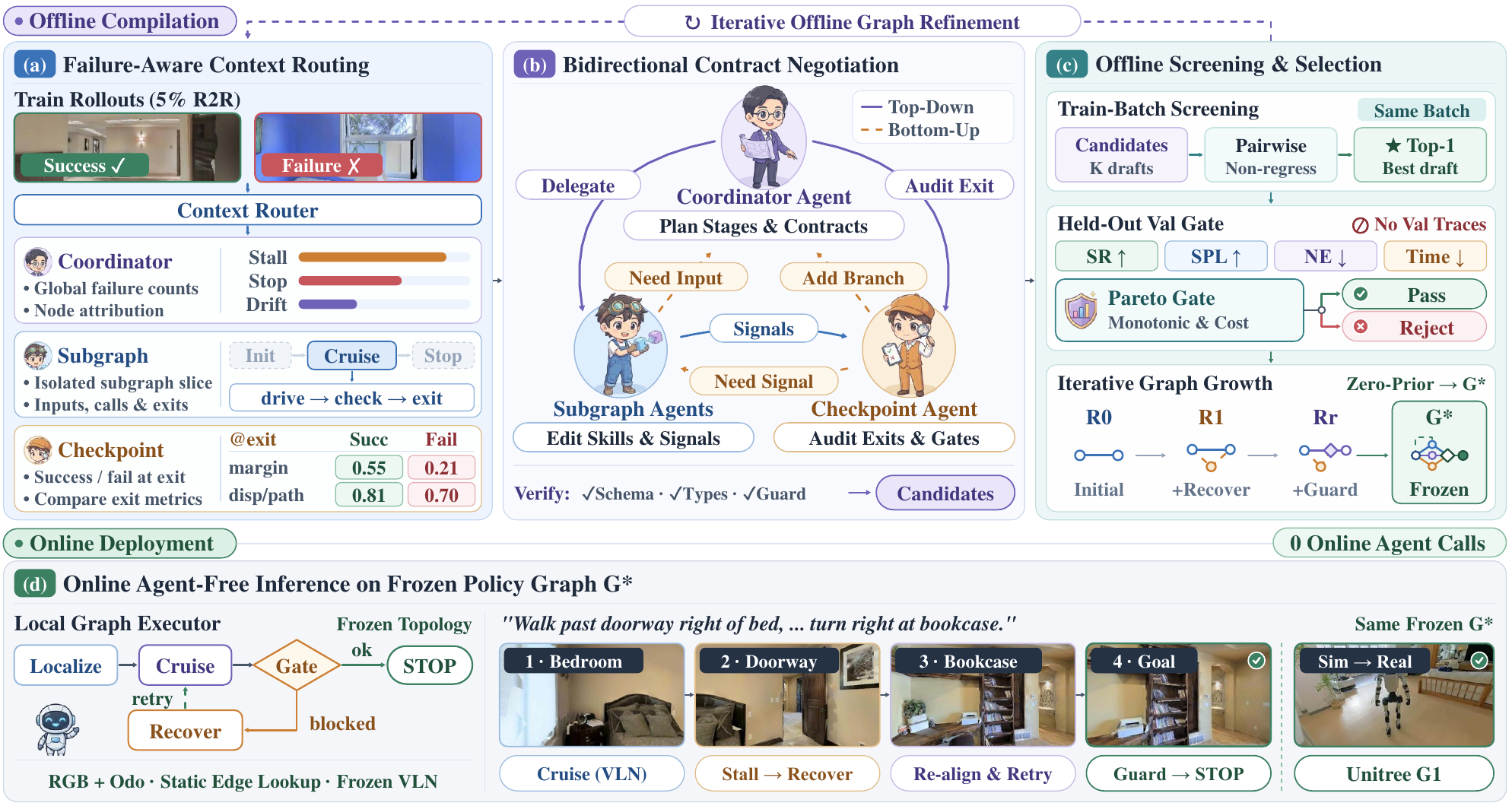}
    \caption{\textbf{Overview of the A2G framework.}
    \textbf{(a)~Failure-Aware Context Routing} routes failure and execution evidence along graph dependencies into role-scoped views for the Coordinator, Subgraph, and Checkpoint agents.
    \textbf{(b)~Bidirectional Contract Negotiation} combines top-down delegation, bottom-up counter-proposals, and static verification with frozen VLN weights.
    \textbf{(c)~Offline Screening \& Selection} evolves a zero-prior graph into a frozen policy graph via paired screening and Pareto gating.
    \textbf{(d)~Online Agent-Free Inference} executes locally over monocular RGB and odometry with zero agent calls, transferring directly to a Unitree~G1 robot.}
    \label{Figure2}
\end{figure}

\subsection{Problem Formulation}
We consider language-conditioned navigation in continuous 3D environments (VLN-CE) from monocular egocentric RGB observations. At each timestep $t$, given a natural language instruction $I$, the current RGB observation $O_t$, a historical observation $O_{t-n}$, the current state $S_t$, and local relative odometry $P_t$, the robot outputs a discrete action $a_t \in A = \{\text{Stop}, \text{Forward}, \text{Left}, \text{Right}\}$ within a step budget $\text{Step}_{\max}$ to reach the target region.

Following the agentic VLN paradigm, navigation decisions span two coupled timescales: low-level motion execution over local visual observations and high-level structural orchestration—deciding which skill to invoke, when to advance subgoals, how to recover from collisions or drift, and when to stop. Unlike existing online agentic VLN frameworks, our goal is to compile multi-agent reasoning entirely offline into a reusable, executable navigation policy graph $G$ while keeping all skill weights frozen in $\mathcal{S}$, through failure-aware context routing and a bidirectional negotiation mechanism among multiple agents. The overall architecture is shown in Fig.~\ref{Figure2}.

\subsection{Navigation as Policy Graph Execution}
\label{sec:pact-execution}

\textbf{Agent-Free Policy Graph and Skill Library.}
To compile agentic reasoning into deterministic local control, A2G represents navigation orchestration as a hierarchical directed control-flow graph over a frozen skill library $\mathcal{S}$. Formally, an A2G navigation policy graph is a hierarchical directed control-flow graph:
\begin{equation}
{G} = \bigl({V}_{\text{root}}, {E}_{\text{start}}, {E}_{\text{cond}}, \{{G}_m\}_{m=1}^{M}, {C}\bigr),
\end{equation}
where ${V}_{\text{root}}$ comprises root subgraph call nodes, checkpoint nodes ${C} \subseteq {V}_{\text{root}}$, a dedicated physical termination node $v_{\text{stop}}$, and terminal end nodes. Static edges ${E}_{\text{start}}$ encode unconditional transitions, while conditional edges ${E}_{\text{cond}}$ dispatch deterministically on discrete routing labels produced by upstream nodes or subgraph exits. Each modular functional subgraph is defined as
\begin{equation}
{G}_m = \bigl({V}_m, {E}^{\text{stat}}_m, {E}^{\text{cond}}_m, {I}_m, {O}_m, {X}_m\bigr),
\end{equation}
where ${V}_m$ contains typed invocations of skills in $\mathcal{S}$ and named exit nodes, ${I}_m$ and ${O}_m$ denote typed input and exported evidence output schemas, and ${X}_m$ is the finite set of declared exit labels (e.g., \texttt{continue}, \texttt{blocked}, \texttt{arrived}, \texttt{retry}, \texttt{candidate\_stop}). At deployment, a lightweight local executor traverses ${G}$ from Start to End purely by evaluating skill outputs and edge mappings, yielding zero online agent calls.

\textbf{Frozen Local Skill Library.}
A frozen local skill library $\mathcal{S}$ contains a diverse set of skills for the policy graph to invoke:
\begin{equation}
\mathcal{S} = \mathcal{S}_{\text{act}} \cup \mathcal{S}_{\text{obs}} \cup \mathcal{S}_{\text{ctrl}},
\end{equation}
where $\mathcal{S}_{\text{act}}$ contains motion, active perception, and recovery skills built around a single frozen monocular VLN backbone (bounded cruising, same-model multi-horizon consensus stepping, tiered obstacle escape, anchor backtracking, and irreversible physical $\textsc{Stop}$), $\mathcal{S}_{\text{obs}}$ provides local sensing and progress telemetry (instruction parsing, odometry path length, displacement-to-path ratio, local trajectory revisit statistics, and VLN token-level uncertainty), and $\mathcal{S}_{\text{ctrl}}$ consists of deterministic scalar and Boolean control gates (threshold gates, sliding-window expressions, and postcondition checks). Crucially, neither an online planning agent nor an external VLM critic resides in $\mathcal{S}$.

\textbf{Dynamic Execution on a Frozen Graph.}
At deployment, $G^{\star}$ is frozen and traversed by a lightweight local executor that maintains the active node $v$ and a typed runtime state buffer $b$. Executing $v$ invokes its bound local skill on $(O_t, P_t, b)$, updates $b$, and produces a discrete routing label $l$; control then transitions deterministically via
\begin{equation}
v' = \delta(v, l;\, E_{\text{stat}}, E_{\text{cond}}).
\label{eq:exec}
\end{equation}
Crucially, although the frozen graph $G^{\star}$ remains fixed at test time, the realized execution path—continuing bounded cruising, escalating to uncertainty-triggered probing, entering local recovery, or confirming physical termination—adapts dynamically to real-time observations with \emph{zero} online planning-agent calls.

\subsection{Failure-Aware Context Routing}
\label{sec:pact-routing}

Directly revising a multi-subgraph policy graph from failed rollouts faces severe failure attribution ambiguity: an identical failure can arise from a missing root-level recovery edge, a misconfigured skill inside one subgraph, or an overly permissive exit criterion at a checkpoint. Feeding raw full-episode logs to a monolithic single-agent reviser conflates these causes and leads to indiscriminate, regressive edits. A2G resolves this via \emph{Failure-Aware Context Routing}, which uses the static dependency structure of $G$ to project training rollout traces $\mathcal{T}_r$ into three role-scoped diagnostic views.

\textbf{Coordinator View.}
The Coordinator agent receives cross-episode failure-mode statistics (e.g., topological drift, kinematic blockage, cyclic oscillation, and premature termination), a structural capability audit of $G$, and node-level attribution comparing triggered versus untriggered success rates and latency for each skill node. This enables the Coordinator agent to localize recurring system-level bottlenecks without inspecting raw per-step trajectories.

\textbf{Per-Subgraph View.}
Each subgraph agent $A_m$ responsible for $G_m$ receives only execution segments touching $G_m$—namely resolved inputs matching ${I}_m$, local skill invocations and payloads, and exit transitions—strictly isolating $A_m$ from unrelated subgraphs and keeping skill revisions localized within its own contract.

\textbf{Checkpoint View.}
For every subgraph exit $e \in {X}_m$, let ${E}_{m,e}$ denote all trace events exiting $G_m$ via $e$, $\phi(\tau, t)$ the exported observable vector at that boundary, and $y(\tau) \in \{0,1\}$ the binary episode success indicator. The Checkpoint agent $A_{\text{chk}}$ receives paired outcome-conditioned empirical distributions of boundary observables:
\begin{align}
{D}_{m,e}^{+} &= \bigl\{\phi(\tau, t) \mid (\tau, t) \in {E}_{m,e},\; y(\tau) = 1\bigr\}, \nonumber \\
{D}_{m,e}^{-} &= \bigl\{\phi(\tau, t) \mid (\tau, t) \in {E}_{m,e},\; y(\tau) = 0\bigr\}.
\label{eq:chk-dist}
\end{align}
Contrasting ${D}_{m,e}^{+}$ against ${D}_{m,e}^{-}$ (over observables such as path length, displacement-to-path ratio, action margin, stop-candidate flags, and recovery counts) exposes whether existing exit postconditions separate successful from failed routes—or whether the subgraph lacks discriminative observables for reliable gating.

\subsection{Multi-Agent Contract Negotiation}
\label{sec:pact-negotiation}
Even with role-scoped diagnostics, decisions across the graph are tightly interdependent. Purely top-down delegation breaks down whenever a subgraph fails to expose an observable needed by a downstream checkpoint, or when an unseparated exit requires a new recovery branch at the root. A2G coordinates multi-agent revisions through Bidirectional Contract Negotiation over explicit subgraph contracts. Each subgraph $G_m$ is governed by a typed contract:
\begin{equation}
k_m = \bigl(I_m, O_m, X_m, \Phi_m\bigr),
\end{equation}
which specifies the subgraph's required typed inputs $I_m$, exported evidence outputs $O_m$, legal exit labels $X_m$, and root-level postcondition predicates $\Phi_m$ enforced by checkpoint nodes $C$ on exits $e \in X_m$. Rather than unstructured multi-agent chat, negotiation follows a typed three-phase protocol per revision round:

\textbf{Phase 1: Top-Down Single-Focus Delegation.}
Grounded in the Coordinator View $V_{\text{coord}}$, the Coordinator agent selects a single unresolved failure focus (e.g., uncertainty-gated consensus escalation, stall/loop recovery, or arrival gating), updates root routing if necessary, and delegates target contracts $\{k_m\}$ to at most $1$--$2$ directly implicated subgraphs. Unrelated working subgraphs are frozen to prevent regression.

\textbf{Phase 2: Local Synthesis and Bottom-Up Counter-Proposals.}
Each delegated subgraph agent $A_m$ revises $G_m$ to fulfill $k_m$, while $A_{\text{chk}}$ inspects ${D}_{m,e}^{+}$ versus ${D}_{m,e}^{-}$ to synthesize or refine $\Phi_m$. Crucially, both $A_m$ and $A_{\text{chk}}$ can emit structured upward \emph{change requests} $\Delta k_m$ of three typed forms: (i) requesting an additional exported observable ($\Delta {O}_m$); (ii) requesting an upstream progress input ($\Delta {I}_m$); and (iii) requesting a new exit label and root recovery transition ($\Delta {X}_m, \Delta E_{\text{cond}}$).

\textbf{Phase 3: Adjudication, Reconciliation, and Static Verification.}
The Coordinator agent adjudicates all counter-proposals, reconciles accepted contract updates across root edges and neighboring subgraphs, and triggers a targeted reconciliation pass for affected subgraph agents and final checkpoint installation. Every assembled candidate graph must pass static verification—checking schema validity, typed data-flow closure, pre-$\textsc{Stop}$ safety gating, and anti-collapse guards—prior to any rollout; invalid candidates receive structured diagnostics for bounded local repair.

\subsection{Offline Revision and Graph Selection}
\label{sec:pact-selection}

At round $r=0$, A2G synthesizes an initial policy graph $G_0$ purely from neutral API signatures of $\mathcal{S}$. In each round $r \in \{1, \dots, R\}$, rolling out the incumbent $G^{\star}$ on a training batch $B_r \subset {D}_{\text{train}}$—which pairs fresh failure episodes with hard and ordinary successes to guard against regressions—yields failure-rich traces ${T}_r$. From ${T}_r$, Failure-Aware Context Routing and Bidirectional Contract Negotiation produce $K$ valid candidates $\{G_r^{(k)}\}_{k=1}^{K}$ exploring complementary hypotheses. Evaluated in a \emph{paired tournament} against $G^{\star}$ on $B_r$, only the best candidate $\hat{G}_r$ passing a strict training non-regression gate advances to validation.

On the held-out selection split ${D}_{\text{dev}}$, promotion follows a monotonic, cost-aware criterion $\operatorname{ParetoAccept}(q_r, q^{\star})$ over $q = (\text{SR}, \text{SPL}, -\text{NE}, -\text{WallTime})$, accepting $\hat{G}_r$ only when it improves navigation quality without disproportionate runtime overhead. Any candidate failing execution or promotion checks is rejected while preserving $G^{\star}$ unchanged. Crucially, all multi-agent diagnosis and negotiation consume \emph{exclusively} training traces ${T}_r$—trajectories from ${D}_{\text{dev}}$ or test splits are never exposed to any agent, preventing any validation data leakage.

\section{Experiments}
\label{sec:experiments}

We evaluate A2G in both simulation and real-world deployment. Following a question-driven evaluation protocol, our experiments are designed to answer four questions:

\textbf{Q1:} How does A2G perform on standard VLN-CE benchmarks compared with trained navigation models and online agentic VLN systems, without invoking any online planning agent at deployment?

\textbf{Q2:} How much do offline multi-agent negotiation, failure-aware context routing, and bidirectional contract negotiation contribute to graph quality and iterative improvement?

\textbf{Q3:} What accuracy--latency--cost trade-off does A2G achieve relative to online agentic VLN and standalone VLN baselines across test-time agent calls, control overhead, runtime, and token consumption?

\textbf{Q4:} How well does the frozen navigation policy graph learned in simulation generalize to real-world humanoid navigation on a Unitree G1 robot?

\begin{table}[t]
\centering
\caption{\textbf{Comparison with VLN-CE methods.} Performance on RxR Val-Unseen is obtained by directly generalizing the iterative results from R2R Val-Unseen, without using any data from RxR. A2G receives monocular S.RGB only; local odometry is used exclusively by the graph's stall/progress detector.}
\label{tab:table1}
\setlength{\tabcolsep}{3.5pt}
\resizebox{\linewidth}{!}{%
\begin{tabular}{lc cccc cccc cccc}
    \toprule
    \multirow{2}{*}{Method} &
    \multirow{2}{*}{Venue} &
    \multicolumn{4}{c}{Observation} &
    \multicolumn{4}{c}{R2R Val-Unseen} &
    \multicolumn{4}{c}{RxR Val-Unseen} \\
    \cmidrule(lr){3-6} \cmidrule(lr){7-10} \cmidrule(lr){11-14}
    & & Pano. & Odo. & Depth & S.RGB &
    NE$\downarrow$ & OSR$\uparrow$ & SR$\uparrow$ & SPL$\uparrow$ &
    NE$\downarrow$ & SR$\uparrow$ & SPL$\uparrow$ & nDTW$\uparrow$ \\
    \midrule
    \multicolumn{14}{l}{\textit{Trained navigation models}} \\
    HPN+DN \citep{krantz2021waypoint}    & ICCV 2021   & $\checkmark$ & $\checkmark$ & $\checkmark$ &  & 6.31 & 40.0 & 36.0 & 34.0 & --   & --   & --   & --   \\
    CMA \citep{hong2022bridging}         & CVPR 2022   & $\checkmark$ & $\checkmark$ & $\checkmark$ &  & 6.20 & 52.0 & 41.0 & 36.0 & 8.76 & 26.5 & 22.1 & 47.0 \\
    Sim2Sim \citep{krantz2022sim2sim}    & ECCV 2022   & $\checkmark$ & $\checkmark$ & $\checkmark$ &  & 6.07 & 52.0 & 43.0 & 36.0 & --   & --   & --   & --   \\
    ETPNav \citep{an2024etpnav}          & TPAMI 2024  & $\checkmark$ & $\checkmark$ & $\checkmark$ &  & 4.71 & 65.0 & 57.0 & 49.0 & 5.64 & 54.7 & 44.8 & 61.9 \\
    HNR \citep{wang2024lookahead}        & CVPR 2024   & $\checkmark$ & $\checkmark$ & $\checkmark$ &  & 4.42 & 67.0 & 61.0 & 51.0 & 5.50 & 56.3 & 46.7 & 63.5 \\
    NaVid \citep{zhang2024navid}         & RSS 2024    &              &              &              & $\checkmark$ & 5.47 & 49.0 & 37.0 & 35.0 & --   & --   & --   & --   \\
    NaViLA \citep{cheng2025navila}       & RSS 2025    &              &              &              & $\checkmark$ & 5.22 & 62.5 & 54.0 & 49.0 & 6.77 & 49.3 & 44.0 & 58.8 \\
    Uni-NaVid \citep{zhang2025uninavid}  & RSS 2025    &              &              &              & $\checkmark$ & 5.58 & 53.3 & 47.0 & 42.7 & 6.24 & 48.7 & 40.0 & --   \\
    StreamVLN \citep{wei2026streamvln}   & ICRA 2026   &              &              &              & $\checkmark$ & 5.43 & 62.5 & 52.8 & 47.2 & 6.72 & 48.6 & 42.5 & 60.2 \\
    DualVLN \citep{wei2026ground}        & ICLR 2026   &              &              &              & $\checkmark$ & 4.05 & 70.7 & 64.3 & 58.5 & 4.58 & 61.4 & 51.8 & 70.0 \\
    OmniNav \citep{xue2026omninav}       & ICLR 2026   & $\checkmark$ &              &              &  & 3.74 & 74.6 & 69.5 & 66.1 & 3.77 & 73.6 & 62.0 & --   \\
    Efficient-VLN \citep{zheng2026efficientvlnsimplestrongbaseline} & arXiv 2025 &  &  &  & $\checkmark$ & 3.29 & 78.2 & 73.2 & 65.0 & 3.18 & 75.6 & 60.0 & --   \\
    Qwen-RobotNav \citep{zhang2026qwenrobotnavtechnicalreportscalable} & arXiv 2026 & $\checkmark$ &  &  &  & 3.74 & 74.6 & 72.1 & 66.6 & 3.58 & 76.5 & 65.7 & 72.5 \\
    SimpleVLN \citep{hong2026simplevlnsimplefrontiervisionlanguage} & arXiv 2026 &  &  &  & $\checkmark$ & 3.29 & 84.1 & 76.7 & 72.6 & 2.51 & 80.1 & 69.9 & 79.8 \\
    \midrule
    \multicolumn{14}{l}{\textit{Agentic VLN systems}} \\
    AgenticNav \citep{li2026agenticnav}  & arXiv 2026  & $\checkmark$ &              & $\checkmark$ &  & 5.19 & 65.0 & 55.0 & 48.4 & --   & --   & --   & --   \\
    HarnessVLN \citep{chen2026harnessvln} & arXiv 2026 & $\checkmark$ &              & $\checkmark$ &  & 4.24 & 77.0 & 58.0 & 35.8 & 9.03 & 28.0 & 21.0 & 41.2 \\
    AgentVLN-3B \citep{xin2026agentvlnagenticvisionandlanguagenavigation} & ECCV 2026 &  &  & $\checkmark$ & $\checkmark$ & 3.88 & 73.5 & 67.2 & 64.7 & 3.92 & 69.5 & 61.3 & 74.6 \\
    Codex CLI                            & --          &              &              &              & $\checkmark$ & 4.49 & 75.0 & 74.0 & 62.5 & 3.14 & 76.3 & 60.0 & 71.9 \\
    NavHarness \citep{shi2026navharnessadaptivegoalsagentic} & arXiv 2026 &  &  &  & $\checkmark$ & 3.27 & 81.5 & 79.0 & 66.6 & 2.42 & 82.5 & 64.7 & 73.8 \\
    \midrule
    \textbf{A2G}                         & --          &              & $\checkmark$ &              & $\checkmark$ & \textbf{2.31} & \textbf{88.2} & \textbf{82.1} & \textbf{73.9} & \textbf{2.19} & \textbf{84.2} & \textbf{71.7} & \textbf{73.8} \\
    \bottomrule
\end{tabular}%
}
\end{table}

\subsection{Experimental Setup}
\textbf{Benchmarks.} We evaluate our method on the standard R2R-CE~\citep{krantz2020beyond} and RxR-CE~\citep{ku2020rxr} benchmarks in the Habitat simulator~\citep{savva2019habitat}. All experiments are conducted on the full Val-Unseen split to evaluate the model's generalization capability.

\textbf{Metrics.} Following standard VLN-CE evaluation~\citep{anderson2018vln}, we report Success Rate (SR), Success weighted by Path Length (SPL), Navigation Error (NE), and Oracle Success Rate (OSR), where an episode succeeds if \texttt{STOP} is triggered within 3\,m of the goal within 500 steps.

\textbf{Implementation Details.}
During offline policy-graph learning, A2G employs GPT-6 Astra with high reasoning effort as the backbone for the Coordinator, per-subgraph, and Checkpoint agents to perform failure-aware context routing and bidirectional contract negotiation. At deployment, A2G executes the frozen policy graph locally with zero online agent calls, invoking a frozen pretrained VLN model based on SimpleVLN~\citep{hong2026simplevlnsimplefrontiervisionlanguage} for low-level motion execution. For real-world evaluation, we deploy A2G on a Unitree G1 humanoid robot. Model inference and policy-graph execution are performed on a server equipped with an NVIDIA GeForce RTX 5090 GPU, which communicates with the physical robot for online vision-and-language navigation.

\subsection{Main Results}
\textbf{Q1: Benchmark Performance on VLN-CE.}
\cref{tab:table1} compares A2G with both trained navigation models and online agentic VLN systems on R2R-CE and RxR-CE Val-Unseen.

\textbf{R2R-CE Val-Unseen.}
A2G achieves \textbf{82.1\%} SR, \textbf{73.9\%} SPL, \textbf{2.31}\,m NE, and \textbf{88.2\%} OSR on the full R2R-CE Val-Unseen split, while making \emph{zero} online agent calls at inference time. Compared with end-to-end trained navigation models, A2G achieves strong navigation accuracy and path efficiency without additional policy-weight training. Furthermore, compared with online agentic VLN frameworks that query a planning agent during rollout, A2G delivers superior monocular performance over all agentic methods while completely eliminating online agent deliberation from the control loop.

\textbf{RxR-CE Val-Unseen.} To evaluate zero-shot cross-benchmark generalization to longer, more fine-grained instructions, we directly transfer the frozen policy graph $G^{\star}$ learned on R2R-CE to RxR-CE Val-Unseen without using any RxR data or further graph revision. Without any task-specific adaptation, A2G attains \textbf{84.2\%} SR, \textbf{71.7\%} SPL, \textbf{2.19}\,m NE, and \textbf{73.8\%} nDTW, surpassing all prior monocular VLN methods and demonstrating that the subgraph contracts and recovery structures learned offline capture shared decision logic that transfers effectively to longer-horizon navigation tasks with higher path-fidelity demands.

\begin{table}[t]
\centering
\caption{\textbf{Ablation study on R2R-CE Val-Unseen.} All variants use frozen SimpleVLN~\citep{hong2026simplevlnsimplefrontiervisionlanguage} (9B by default; 4B for A2G-4B) with zero online agent calls. \textit{Routing}: Failure-Aware Context Routing; \textit{Negot.}: Bidirectional Contract Negotiation.}
\label{tab:ablation}
\begin{adjustbox}{max width=\linewidth}
\begin{tabular}{l ccc cccc}
\toprule
Method & Routing & Negot. & Multi-agent & NE$\downarrow$ & OSR$\uparrow$ & SR$\uparrow$ & SPL$\uparrow$ \\
\midrule
VLN Only       & \ding{55} & \ding{55} & \ding{55} & 3.29 & 84.1 & 76.7 & 72.6 \\
Single-Agent   & \ding{55} & \ding{55} & \ding{55} & 3.51 & 73.1 & 69.1 & 62.5 \\
Initial graph  & \ding{55} & \ding{55} & \ding{51} & 3.41 & 73.5 & 69.4 & 63.1 \\
Negotiation    & \ding{55} & \ding{51} & \ding{51} & 3.35 & 75.1 & 70.7 & 64.0 \\
Routing        & \ding{51} & \ding{55} & \ding{51} & 2.63 & 84.7 & 79.6 & 72.3 \\
\midrule
\textbf{A2G-4B} & \ding{51} & \ding{51} & \ding{51} & 2.51 & 83.4 & 80.6 & 73.9 \\
\textbf{A2G-9B} & \ding{51} & \ding{51} & \ding{51} & \textbf{2.31} & \textbf{88.2} & \textbf{82.1} & \textbf{73.9} \\
\bottomrule
\end{tabular}
\end{adjustbox}
\end{table}

\begin{figure}[t]
    \centering
    \includegraphics[width=\linewidth]{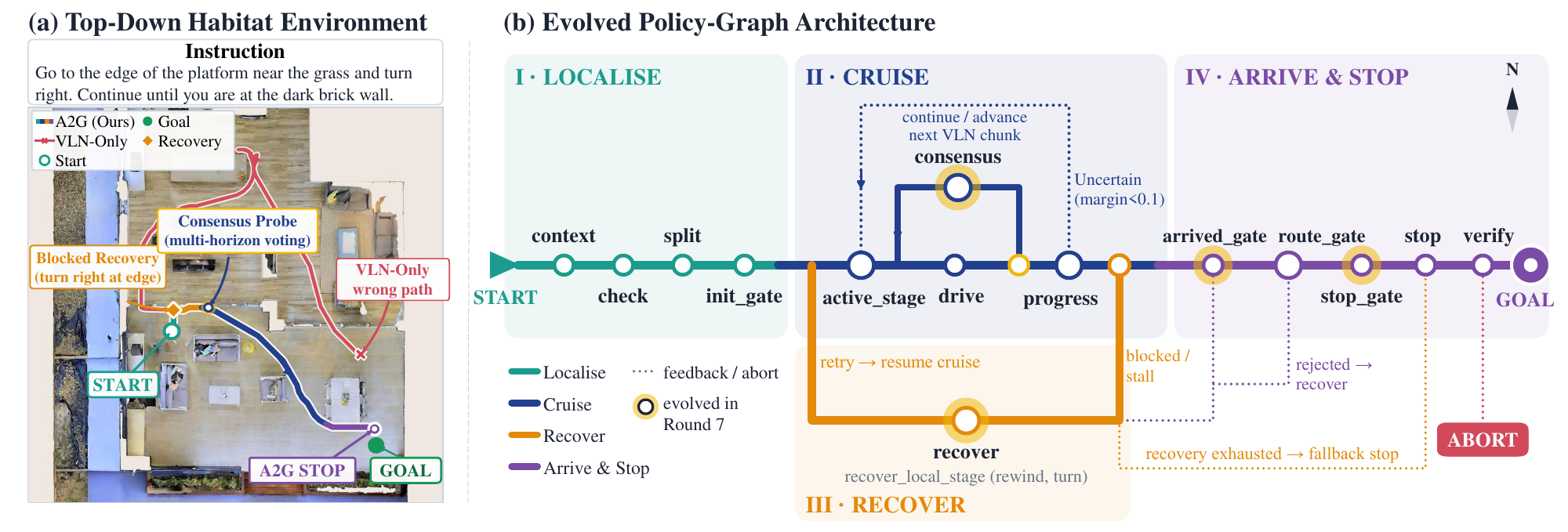}
    \caption{\textbf{Qualitative rollout and evolved policy graph $G^{\star}$.}
    \textbf{(a)}~On an unseen R2R-CE Habitat episode, VLN-Only drifts onto a wrong path, whereas A2G triggers \emph{Blocked Recovery} at the platform edge, resolves ambiguity via \emph{Consensus Probe}, and stops at the goal.
    \textbf{(b)}~Frozen for agent-free execution, $G^{\star}$ coordinates four stages (\emph{Localise}, \emph{Cruise}, \emph{Recover}, and \emph{Arrive \& Stop}) with deterministic feedback and stop-gating loops.}
    \label{Figure5}
\end{figure}

\subsection{Ablation Study and Model Analysis}
\textbf{Q2: Component Decomposition and Multi-Agent Negotiation.}
To evaluate the effectiveness of each component in A2G, we conduct ablations on R2R-CE Val-Unseen. \cref{tab:ablation} summarizes the effectiveness of each stage, from the standalone frozen VLN skill and the unrefined initial graph to the full A2G framework.

As shown in \cref{tab:ablation}, A2G reaches \textbf{82.1\%} SR / \textbf{73.9\%} SPL purely through offline graph-level orchestration, outperforming both the standalone VLN baseline (76.7\% / 72.6\%) and the initial policy graph (69.4\% / 63.1\%). Removing dependency-aware credit assignment—via either \emph{w/o Context Routing} or \emph{Single-Agent} revision—degrades SR by \textbf{11.4--13.0} points, as global failure summaries conflate motion errors, premature exits, and stopping thresholds. Likewise, disabling upward counter-proposals (\emph{w/o Contract Negotiation}) drops SR by \textbf{2.5} points, since the Checkpoint agent cannot request missing progress observables or recovery branches, allowing unresolved local errors to accumulate across stages.

\begin{figure}[t]
    \centering
    \includegraphics[width=\linewidth]{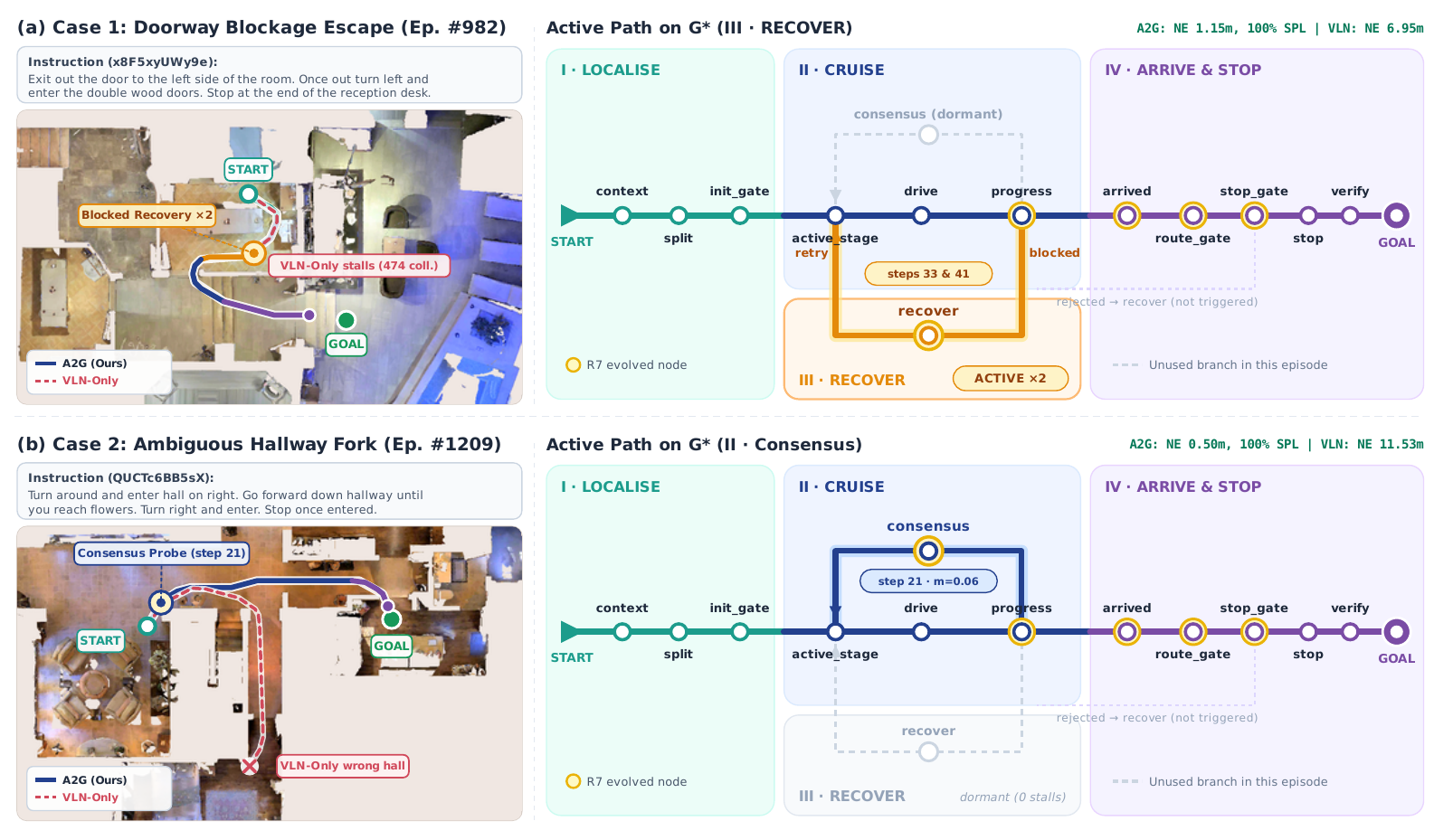}
    \caption{\textbf{Dynamic execution paths on the same frozen policy graph $G^{\star}$ across distinct R2R-CE failure modes.}
    Complementary to Fig.~\ref{Figure5} (which triggers both branches), $G^{\star}$ selectively activates only the required branch at test time with zero online agent calls:
    \textbf{(a)~Doorway Blockage Escape (Ep.982):} VLN-Only stalls in the doorway (474 collisions, NE 6.95\,m), whereas $G^{\star}$ fires the \emph{III~$\cdot$~RECOVER} loop twice (steps 33 \& 41) while leaving \emph{Consensus} dormant, reaching the goal at NE 1.15\,m (100\% SPL).
    \textbf{(b)~Ambiguous Hallway Fork (Ep.1209):} VLN-Only turns down the wrong corridor (NE 11.53\,m), whereas $G^{\star}$ triggers the \emph{II~$\cdot$~Consensus} probe at step~21 (action margin $m=0.06$) with zero recovery calls, arriving at NE 0.50\,m.}
    \label{Figure6}
\end{figure}

\vspace{0.5em}
\noindent
\begin{minipage}[c]{0.50\linewidth}
    \centering
    \includegraphics[width=\linewidth]{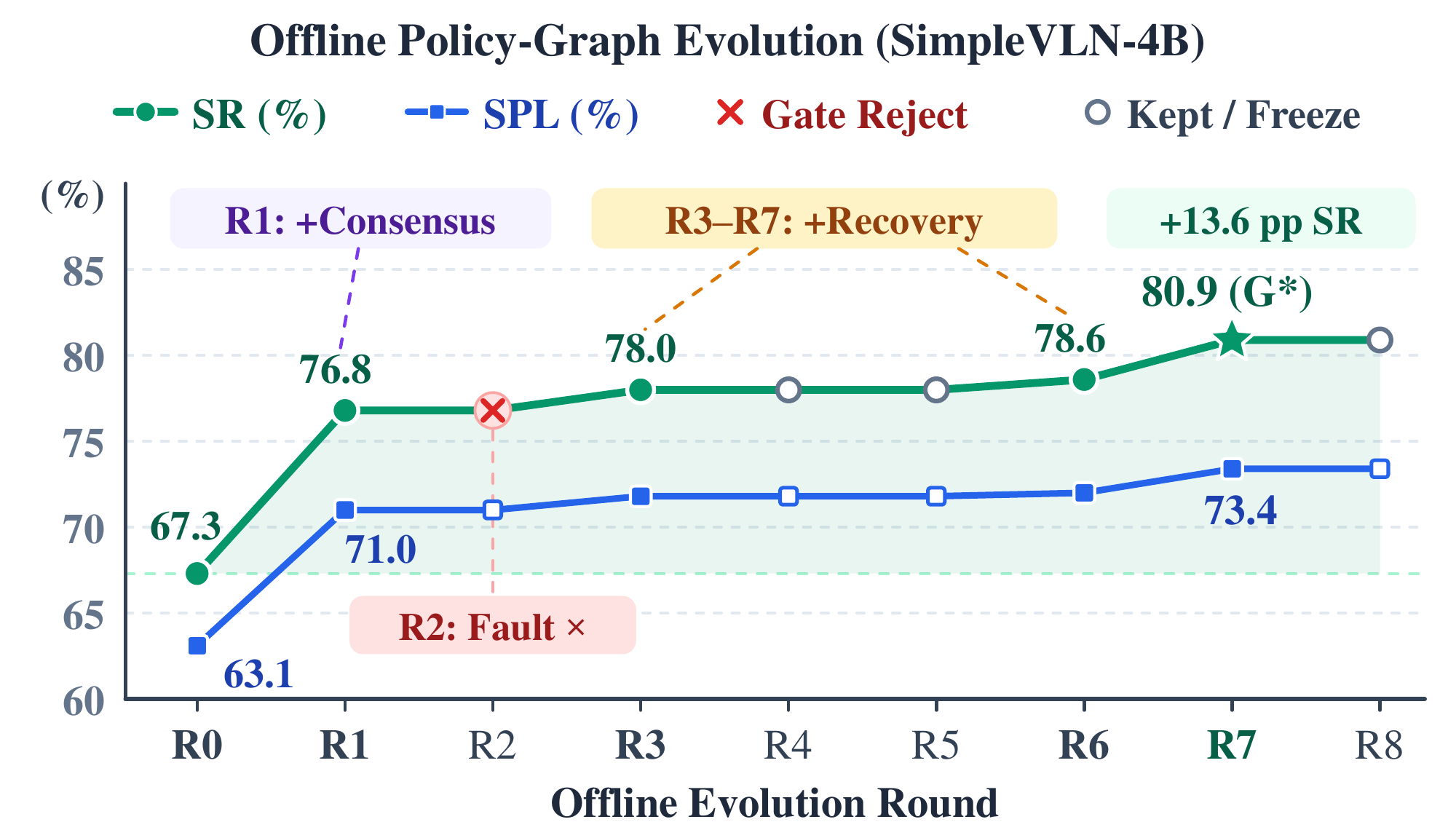}
    \captionof{figure}{\textbf{Offline policy-graph evolution and cross-backbone transfer.}
    Compiled offline atop frozen SimpleVLN-4B from zero-prior seed (\textbf{R0}) to convergence (\textbf{R8}), $G^{\star}$ transfers zero-shot to SimpleVLN-9B without re-evolution (82.1\% SR).}
    \label{Figure3}
\end{minipage}%
\hfill
\begin{minipage}[c]{0.47\linewidth}
    \textbf{Offline Evolution and Cross-Backbone Transfer.}
    \cref{Figure3} traces this offline compilation from the zero-prior seed (\textbf{R0}) atop the lightweight frozen SimpleVLN-4B backbone on a held-out development split. Multi-agent revision introduces uncertainty-gated consensus at \textbf{R1} (67.3\% $\rightarrow$ 76.8\% SR), rejects a faulty candidate at \textbf{R2} via the promotion gate, and calibrates recovery and stopping across \textbf{R3--R7} to reach 80.9\% SR and 73.4\% SPL before converging at \textbf{R8}. Crucially, because $G^{\star}$ captures backbone-agnostic decision logic, transferring this frozen 4B-compiled graph \emph{zero-shot} to SimpleVLN-9B requires no re-evolution and directly attains 82.1\% SR on R2R-CE.
\end{minipage}
\vspace{0.5em}

\textbf{Qualitative Analysis of Dynamic Branching.}
Beyond aggregate metrics, Figs.~\ref{Figure5} and~\ref{Figure6} illustrate how the \emph{same} frozen policy graph $G^{\star}$ adapts its realized control path to distinct runtime failure modes without modifying graph topology or invoking an online agent. Whereas Fig.~\ref{Figure5} engages both blocked recovery and consensus probing along a single trajectory, Fig.~\ref{Figure6} highlights two clean single-branch activations on unseen R2R-CE layouts: in Ep.982 (Fig.~\ref{Figure6}a), odometry stall detection triggers \emph{III~$\cdot$~RECOVER} twice to escape a tight doorway where standalone VLN accumulates 474 collisions, while keeping the consensus branch completely dormant; conversely, in Ep.1209 (Fig.~\ref{Figure6}b), a low action-probability margin ($m=0.06$) at an ambiguous corridor fork activates the \emph{II~$\cdot$~Consensus} probe to pick the correct hallway without ever invoking recovery.
% These rollouts confirm that compiled deterministic guards selectively pay local computation only when environmental ambiguity or physical blockage actually arises.

\begin{table}[t]
\centering
\caption{\textbf{Deployment efficiency on R2R-CE Val-Unseen.} We report mean online planning-agent calls per episode (\textit{Calls}), LLM tokens per episode (\textit{Tokens/ep.}), control-plane latency excluding local VLN inference (\textit{Orch.\ Lat.}), and per-episode runtime alongside its ratio to each method's standalone VLN (\textit{Wall / Rel.}); ``--'' denotes unreported values. $^{\dagger}$From NavGPT-3~\citep{zhou2026navgpt3harnessingcontexthierarchical}. $^{\ddagger}$From NavHarness~\citep{shi2026navharnessadaptivegoalsagentic}. $^{\S}$Amortized offline iteration token cost per episode (4.79M total offline iteration tokens), while online token usage is zero.}
\label{tab:efficiency}
\begin{adjustbox}{max width=\linewidth}
\begin{tabular}{l cccc}
\toprule
Method & Calls$\downarrow$ & Tokens/ep.$\downarrow$ & Orch.\ Lat.\ (ms)$\downarrow$ & Wall (s) / Rel.$\downarrow$ \\
\midrule
\multicolumn{5}{l}{\emph{Published Online Agentic VLN}} \\
NavHarness$^{\ddagger}$           & --   & 581k & --    & -- \\
Online Agentic (Sync)$^{\dagger}$  & 10.7 & 191k & 6,200 & 66.8 (1.51$\times$) \\
Online Agentic (Async)$^{\dagger}$ & 3.9  & 155k & --    & 79.1 (1.79$\times$) \\
\midrule
\multicolumn{5}{l}{\emph{Ours on R2R-CE Val-Unseen}} \\
VLN Only     & 0 & 0 & 9.0 & 69.7 (1.00$\times$) \\
\textbf{A2G} & \textbf{0} & \textbf{0} (2.6k$^{\S}$) & \textbf{9.6} & 83.2 (\textbf{1.19$\times$}) \\
\bottomrule
\end{tabular}
\end{adjustbox}
\end{table}

\textbf{Q3: Runtime Efficiency and Iteration Cost.}
A central motivation of A2G is eliminating online planning-agent latency during deployment. \cref{tab:efficiency} compares A2G against the standalone VLN baseline and online agentic VLN counterparts on R2R-CE episodes.

As shown in \cref{tab:efficiency}, online agentic VLN systems incur substantial runtime and token overhead at deployment. In its planner-only configuration, NavGPT-3 requires \textbf{10.7} planning calls, \textbf{6,200}\,ms per-decision latency, and \textbf{191k} tokens per episode (1.51$\times$ its standalone baseline runtime); even when paired with an 8B VLA, it still invokes \textbf{3.9} online calls and \textbf{155k} tokens per episode while reaching 1.79$\times$ baseline inference time. Likewise, NavHarness consumes \textbf{581k} tokens per R2R-CE episode (and \textbf{1,539k} per RxR-CE episode). By shifting multi-agent reasoning offline into a frozen policy graph, A2G eliminates online agent calls (\textbf{0} calls, \textbf{0} online tokens) and cuts control-plane decision latency by over 600$\times$ to \textbf{9.6--9.9}\,ms—matching the 9.0\,ms local overhead of standalone VLN execution. As a result, A2G (9B) keeps total wall-clock time to only \textbf{1.19$\times$} its standalone 9B baseline while markedly improving accuracy. Moreover, the entire offline graph evolution to obtain $G^{\star}$ consumes only \textbf{4.79M} tokens once—roughly the online cost of running NavHarness on just \textbf{8} R2R-CE episodes—amortizing to \textbf{2.6k} tokens per episode across R2R-CE Val-Unseen (60$\times$--223$\times$ lower than online agentic counterparts).

\begin{figure}[t]
    \centering
    \includegraphics[width=\linewidth]{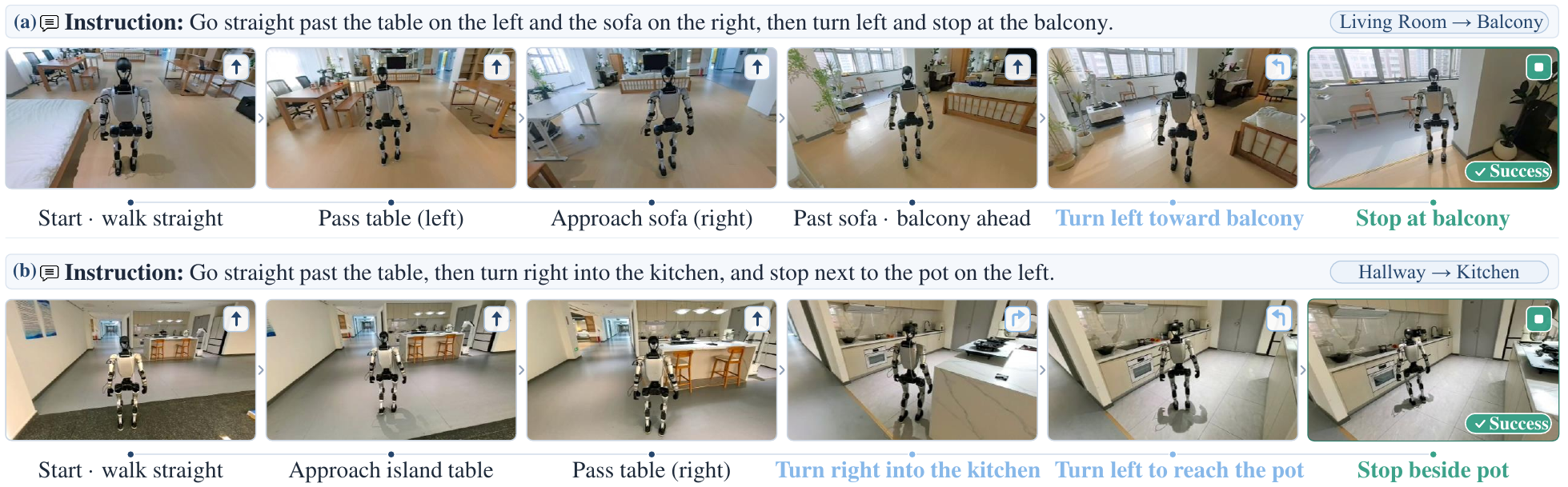}
    \caption{\textbf{Zero-shot real-world deployment of A2G on a Unitree G1 humanoid robot.}
    Compiled purely in simulation from 5\% of R2R-CE training episodes, the frozen policy graph $G^{\star}$ transfers directly to unseen indoor home-like layouts.
    \textbf{(a)}~The robot walks past the table and sofa, executes the required left turn, and stops accurately at the balcony.
    \textbf{(b)}~The robot navigates past the kitchen island into the narrow aisle and terminates cleanly beside the target pot on the left countertop.}
    \label{Figure4}
\end{figure}

\subsection{Real-World Experiments}
\textbf{Q4: Real-World Deployment on Unitree G1.}
To assess real-world transferability and deployment responsiveness, we deploy A2G's policy graph directly on a Unitree G1 humanoid robot without real-world graph re-negotiation.

\textbf{Real-World Performance.}
% As shown in Fig.~\ref{Figure4}, although $G^{\star}$ is compiled purely in simulation, it transfers zero-shot to unseen indoor rooms across real lighting and clutter. Using only monocular RGB and local odometry, the robot passes the table and sofa to stop at the balcony (Fig.~\ref{Figure4}a), and navigates around the kitchen island through a narrow aisle to stop beside the pot (Fig.~\ref{Figure4}b). Executing all routing, recovery, and arrival gating deterministically on the local server with zero online agent calls avoids cloud latency and enables responsive closed-loop navigation.
As illustrated in Fig.~\ref{Figure4}, although $G^{\star}$ is compiled purely in simulation from 5\% of R2R-CE training episodes without any real-world fine-tuning or graph re-optimization, it transfers directly to unseen physical indoor rooms with distinct lighting, textures, cluttered furniture layouts, and real humanoid locomotion dynamics. In the living-room-to-balcony task (Fig.~\ref{Figure4}a), the robot steadily walks past the dining table and sofa, executes the instructed left turn toward the balcony, and terminates accurately at the target region. In the more constrained hallway-to-kitchen task (Fig.~\ref{Figure4}b), it navigates around the island table, turns right into the narrow kitchen aisle, realigns toward the left countertop, and stops cleanly beside the target pot. Throughout both rollouts, A2G relies solely on egocentric monocular RGB and local odometry—using the frozen graph's shared decision logic to monitor progress, handle local uncertainty or narrow-passage adjustments, and gate physical termination until the landmark condition is satisfied. Moreover, because all skill selection, progress verification, and recovery transitions execute deterministically on the local server with zero online planning-agent calls, A2G avoids cloud API latency and enables smooth, responsive closed-loop humanoid navigation in real environments.

\section{Related Work}
\label{sec:related_work}

\subsection{LLM-Driven VLN}
Recent advances in Large Language Models and Vision-Language Models have substantially propelled VLN through strong semantic understanding and reasoning, spanning three main paradigms. First, topology- and map-based methods~\citep{chen2021topological,georgakis2022cross,an2022bevbert,wang2023gridmm,liu2023bevgraph,wang2023dreamwalker,an2024etpnav,wang2024lookahead,peng2026dynamic,peng2026lcgnav,liu2026tagavlm,Bridging_the_2D-3D_Gap,fang2026hierarchicalsemanticaugmentednavigationoptimal} construct topological, bird's-eye-view, or hierarchical semantic-geometric maps online for high-level path planning, while delegating motion execution to low-level controllers. Second, end-to-end methods~\citep{hong2021vlnbert,wang2023scaling,zhang2024navid,cheng2025navila,zhang2025uninavid,shi2025fastsmartway,wei2026streamvln,zheng2026efficientvlnsimplestrongbaseline,hong2026simplevlnsimplefrontiervisionlanguage,xue2026omninav,li2026spaactspatiallyactivatedtransitionlearning} directly train recurrent or Multimodal Large Language Model policies—increasingly augmented with diffusion action heads~\citep{sridhar2023nomadgoalmaskeddiffusion,cai2025navdp,shi2025dagger}, reinforcement fine-tuning~\citep{qi2025vlnr1,he2025s2e}, or generalist multi-task objectives~\citep{zheng2024generalist,yin2025unigoal,luo2025navimaster}—to map continuous visual observation histories and language instructions to navigation actions or waypoints. Third, dual-system architectures~\citep{NEURIPS2025_8cf37604,song2025hume,internnavteam2025internvlan1,huang2026sedualvln,wei2026ground} decouple low-frequency high-level semantic reasoning (the slow system) from high-frequency low-level trajectory generation (the fast system), striking a balance between semantic reasoning capability and real-time control. Across broader embodied policy learning, parallel advances in visuomotor policy grounding and one-step action generation~\citep{wang2025flowram,wang2026flow2act}, 3D dynamics and generative world modeling~\citep{tian2025dynarend,wang2025sampo,wang2026sampopp}, retrieval-augmented dexterity~\citep{yang2026ragrasp}, and camera-viewpoint generalization~\citep{wang2026gensplat} have also steadily strengthened low-level perceptual and action representations. Despite progress in semantic alignment and continuous motion generation~\citep{Wang_2026_CVPR_progess,Yang_2026_CVPR,Wang_2026_CVPR_D3D}, these methods lack structured multi-skill orchestration, sub-goal verification, and deviation recovery, limiting generalization under unseen layouts and compounding drift.

\subsection{Agentic VLN}
Agent-based VLN introduces a runtime planning agent to orchestrate high-level reasoning and low-level execution. Early works leverage large models combined with visual descriptions or dynamic maps for explicit path planning~\citep{zhou2024navgpt,chen2024mapgpt,zhang2025mapnav}, or employ interactive and collaborative reasoning for decision-making~\citep{xiong2026sfconav,Li_2026_CVPR}, while more recent studies~\citep{li2026agenticnav,chen2026harnessvln,xin2026agentvlnagenticvisionandlanguagenavigation,shi2026navharnessadaptivegoalsagentic,zhou2026navgpt3harnessingcontexthierarchical,zhou2026navigentgeometrygroundedagenticframework} further decompose navigation into modular skills, invoking different skills during inference to handle complex instructions and local deviations. In the field of embodied robotics, a wide range of agent-based and hierarchical paradigms have also emerged, including integrating specialized navigation and Vision-Language-Action (VLA) models as executable tools for agentic planning~\citep{bu2025univla,zhang2026qwenrobotnavtechnicalreportscalable,gao2025octonav,li2026agenticnav}, aligning semantic cognition with world action modeling through event-driven interfaces~\citep{wang2026cogwam}, and developing memory-driven policy orchestration, failure recovery, and self-improvement frameworks for long-horizon tasks~\citep{Zhang_2025_ICCV,zeng2026janusvln,xin2026decovln,zhou2026navigentgeometrygroundedagenticframework}. These systems reflect the current trend in embodied AI evolving from single-policy learning toward ``high-level semantic orchestration + low-level skill execution.'' However, these methods keep the planning agent in the online control loop, waiting on agent responses for skill selection, transitions, or recovery. Even with reduced call frequency~\citep{xiong2026sfconav,shi2026navharnessadaptivegoalsagentic} or asynchronous execution~\citep{wei2026ground,huang2026sedualvln,NEURIPS2025_8cf37604,internnavteam2025internvlan1}, they still incur substantial latency, API overhead, and deployment costs.

\section{Conclusion and Discussion}
\label{sec:conclusion}

In this paper, we revisited whether adaptive vision-and-language navigation requires an online planning agent and introduced \textbf{A2G} (\textbf{A}gents to \textbf{G}raphs), shifting multi-agent reasoning to offline policy-graph compilation. Through Failure-Aware Context Routing and Bidirectional Contract Negotiation, specialized agents iteratively refine skill interfaces, exit gates, and recovery branches while keeping all skill weights frozen. At deployment, the frozen graph adapts dynamically with zero online agent calls, achieving 82.1\% SR on R2R-CE (using 5\% training data), 84.2\% zero-shot SR on RxR-CE, and responsive closed-loop navigation on a Unitree G1 humanoid robot.

\textbf{Discussion: Online Agents or Better Execution Frameworks?}
Our findings motivate a broader reflection for both VLN and general-purpose Vision-Language-Action (VLA) research: \emph{do embodied models genuinely require an online planning agent in the control loop, or has the latent capability of existing VLN/VLA backbones simply been under-utilized?} Notably, A2G updates \emph{zero} weights of the underlying SimpleVLN model, yet lifts R2R-CE success rate from 76.7\% to 82.1\%, transfers zero-shot to RxR-CE (84.2\% SR) and across model scales (4B $\rightarrow$ 9B), and generalizes directly to real humanoid hardware. This suggests that many failure modes commonly attributed to weak perceptual or visuomotor policies—wedging in doorways, hesitating at ambiguous forks, or stopping prematurely—often reflect not a lack of raw model competence, but the lack of a disciplined execution framework that monitors uncertainty, invokes bounded recovery, and verifies completion before committing to irreversible actions.

From this perspective, what our offline multi-agent evolution (driven by GPT-6 Astra) discovers is not episodic memorization, but a reusable \emph{capability-unlocking scaffolding} tailored to embodied control—echoing broader efforts to structure clean interfaces between semantic cognition, world dynamics, and continuous action models~\citep{wang2026cogwam,wang2026sampopp,wang2026flow2act}. Rather than paying high online token and latency costs on every rollout to rediscover the same operational heuristics, offline compilation distills those patterns once into deterministic, zero-latency control flow. At the same time, this raises an open question on where compiled graphs end and true online reasoning begins: scenarios involving open-ended human dialogue, dynamic goal renegotiation, or novel tool composition will likely still benefit from test-time deliberation. We view a \emph{compile-and-escalate} paradigm—compiling recurring decision logic offline into lightweight policy graphs while invoking online agents only for genuinely novel semantic exceptions—as a compelling direction for scaling capable, real-time embodied AI.

% \section*{AI Use Statement}
% During the course of this research and the preparation of this manuscript, we used large language models and AI assistants from the GPT and Gemini families. Specifically, beyond the offline multi-agent policy-graph construction evaluated as part of our proposed framework, these tools were used to assist with code implementation and debugging, drafting and formatting figures, and polishing the writing for clarity and grammar. All technical ideas, experimental setups, empirical results, figures, and final text were carefully verified by the authors, who take full responsibility for the entire content of the paper.

% \section*{Impact Statement}
% This paper presents work whose goal is to advance the field of Machine Learning. There are many potential societal consequences of our work, none which we feel must be specifically highlighted here.

% =====================================================================
% References
% =====================================================================

\clearpage

\bibliography{paper}
\bibliographystyle{unsrtnat}

\end{document}